\documentclass[a4paper,fleqn]{cas-dc}

\usepackage[numbers,sort&compress]{natbib}
\usepackage{amsmath}
\usepackage{amssymb}
\usepackage{graphicx}
\usepackage{url}
\usepackage{textcomp}
\def\tsc#1{\csdef{#1}{\textsc{\lowercase{#1}}\xspace}}
\tsc{WGM}
\tsc{QE}
\tsc{EP}
\tsc{PMS}
\tsc{BEC}
\tsc{DE}

\usepackage{xcolor}

\definecolor{citeblue}{HTML}{0066FF}
\definecolor{linkteal}{HTML}{00A388}

\hypersetup{
    colorlinks=true,
    citecolor=citeblue,
    linkcolor=linkteal,
    urlcolor=black
}

\begin{document}
\let\WriteBookmarks\relax
\def\floatpagepagefraction{1}
\def\textpagefraction{.001}
\shorttitle{}
\shortauthors{T. Zhang et~al.}

\title [mode = title]{A Hydraulic Robotic Catheter with Embodied Contact Sensing for Endoluminal Navigation}                      

\affiliation[1]{organization={Department of Biomedical Engineering, The Chinese University of Hong Kong},
                city={Hong Kong},
                country={China}}
\affiliation[2]{organization={Department of Electronic Engineering, The Chinese University of Hong Kong},
                city={Hong Kong},
                country={China}}

\author[1]{Tinghua Zhang}
\fnmark[1]

\author[1]{Zihan Jia}
\fnmark[1]

\author[1]{Zhiying Li}

\author[2]{Zewen Niu}

\author[1]{Ruiyang Zhang}

\author[1]{Bingyan Fang}

\author[1]{Yifeng Li}

\author[1]{Jarinyagon Chantawannakul}

\author[1]{Wu Yuan}
\cormark[1]
\ead{wyuan@cuhk.edu.hk}

\cortext[cor1]{Corresponding author}
\fntext[fn1]{These authors contributed equally to this work.}

\begin{abstract}
Dexterous navigation in narrow and tortuous anatomical
pathways requires both active steering and the perception
of mechanical interactions with surrounding tissues.
However, integrating these capabilities within slender
robotic catheters remains challenging due to the limited
space available for additional sensing and actuation
components.
Here, we present a hydraulic robotic catheter that
integrates active distal steering and embodied contact
sensing within a single hydraulic circuit.
The catheter incorporates a dual-material bending actuator
with an asymmetric stiffness distribution and a centrally
located hydraulic chamber.
Fluid injection generates directional bending, whereas
contact-induced deformation during subsequent advancement
produces measurable pressure changes after the steering
input is released.
This bidirectional fluid-structure coupling enables
contact sensing without dedicated distal sensors.
The fabricated 3-mm-diameter actuator achieved a maximum
mean bending angle of $176.6^\circ$.
Navigation experiments in a bronchial phantom demonstrated
active branch selection and contact monitoring, with a
pressure increase of 0.28~kPa observed during local
actuator buckling.
These results highlight the potential of embodied contact
sensing for compact robotic catheters in endoluminal
navigation.
\end{abstract}


\maketitle

\begin{figure*}[t]
    \centering
    \includegraphics[width=\textwidth]
    {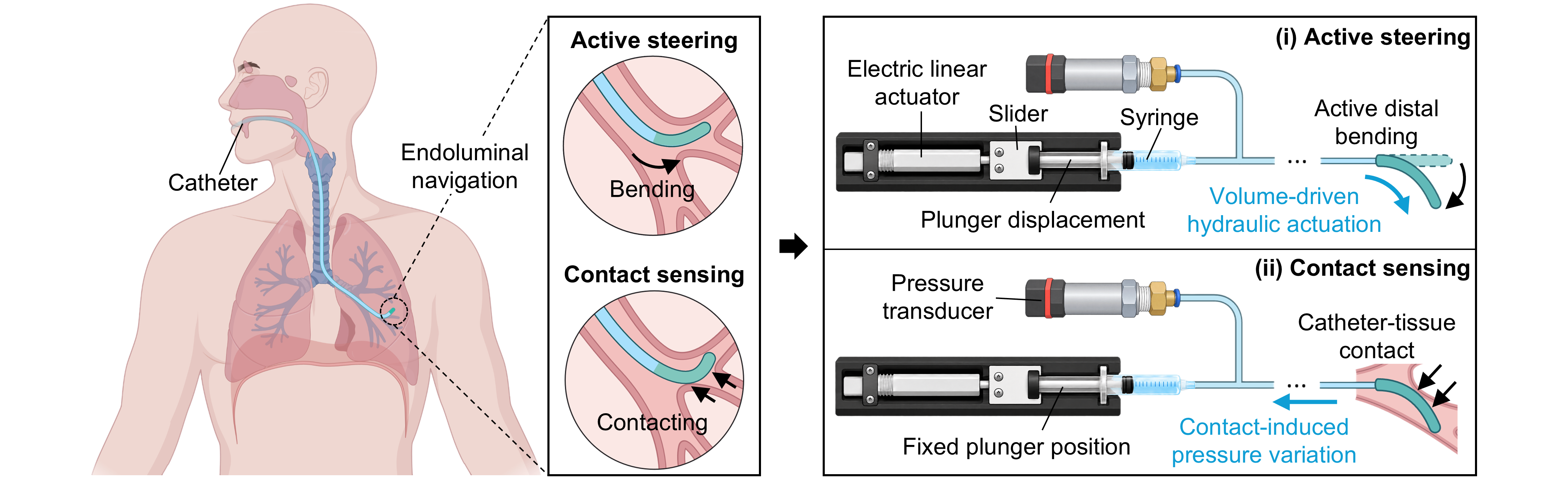}
    \caption{\textbf{Concept and operating principles of the
    hydraulic robotic catheter with embodied contact sensing
    for endoluminal navigation.}
    The catheter is illustrated in a bronchoscopic application
    scenario.
    (i) Active steering: a proximal electric linear actuator
    regulates the injected liquid volume to control distal
    bending and facilitate access to anatomical branches.
    (ii) Embodied contact sensing: following the release of
    the steering input, the syringe plunger is held stationary.
    Contact-induced deformation of the distal actuator generates
    hydraulic pressure changes that are measured by a proximal
    pressure transducer.}
    \label{fig:concept}
\end{figure*}

\section{Introduction}
\label{sec:introduction}

Minimally invasive interventions have transformed the diagnosis and treatment of a wide range of diseases by enabling access to anatomically challenging regions of the human body through small incisions or natural luminal pathways \cite{lin2025minimally,xu2024ultrathin,jeganathan2025minimally,liu2024haptics,xu2025patient}.
Among the instruments employed in these procedures, catheters play a fundamental role in anatomical navigation, diagnostic imaging, therapeutic delivery, and localized tissue interventions \cite{wang2021kinematic,zhang2024towards,zhang2024submillimeter,zhang2026stabilizing}.
Their applications span a broad range of clinical procedures, including endovascular interventions, cardiac ablation, bronchoscopic procedures, and gastrointestinal and pancreatobiliary examinations \cite{chantawannakul2026toward,zhang2024pneumaoct,yuan2024motor,xu2026endoscopic}.
Despite advances in catheter-based instrumentation, achieving dexterous navigation while maintaining controlled mechanical interactions with surrounding tissues remains challenging, particularly in narrow and tortuous anatomical pathways.

Conventional catheters primarily rely on proximal insertion,
retraction, and axial rotation for distal navigation.
The transmission of these motions to the distal tip is
affected by shaft flexibility, friction, and anatomical
constraints, limiting maneuverability in sharply curved
pathways and small anatomical branches.
To overcome these limitations, various active steering
mechanisms have been investigated, including tendon-driven
actuation, concentric tube mechanisms, magnetic actuation,
and fluidic actuation
\cite{Hu2018SteerableCatheter,zhang2026learning,
xue2024magnetic,Gopesh2021HydraulicMicrocatheter,
lai2026single}.
By enabling controlled deformation of the distal segment, actively steerable catheters facilitate access to otherwise difficult-to-reach anatomical regions.
However, improved maneuverability alone provides limited information about the mechanical interactions between the catheter and its surroundings.
During advancement, contact with the luminal wall may restrict distal motion, and continued insertion under such conditions can lead to excessive local loading and tissue injury.
The ability to perceive these interactions is particularly
important in robot-assisted interventions, where the tactile
feedback available during manual manipulation is often diminished or absent \cite{Pantano2026ForceMeasurement,guan2026iontronic}.
Integrating active steering with contact sensing is therefore important for enabling controlled navigation in confined anatomical environments.

Existing approaches to sensing catheter-tissue interactions include proximal force measurement, model-based force estimation, and dedicated distal sensing.
Proximal force measurement offers a relatively straightforward implementation without introducing additional components into the distal segment.
However, the measured forces may include contributions from distributed shaft friction, catheter deformation, and contact along the insertion pathway, making it difficult to isolate distal mechanical interactions \cite{Pantano2026ForceMeasurement}.
Model-based approaches infer external loads from observable mechanical states, although their accuracy depends on the underlying mechanical model and the availability of sufficient information about the catheter configuration and external constraints.
Dedicated distal sensors, including electrical, magnetic, and fiber-optic transducers, have been extensively investigated to provide localized measurements of catheter-tissue interactions \cite{Cheng2021ContactForce,pan2026mitigating,Tarman2026SmartCatheters,dong2026fiber}.
For example, fiber Bragg grating sensors integrated with miniature elastic structures enable the measurement of multiaxial contact forces at the instrument tip \cite{dong2026hollow,dong2026highprecision}.
Despite these advances, the integration of dedicated sensing elements generally requires additional transduction structures, signal transmission pathways, or interrogation systems.
As catheter dimensions decrease, accommodating these components becomes increasingly challenging, particularly when steering, imaging, and therapeutic functions must share the available cross-sectional area.
These constraints motivate alternative sensing strategies that exploit the existing materials and mechanical structure of the catheter.

From the perspective of embodied sensing, the materials and mechanical structure of a robotic system can contribute directly to the perception of interactions with its environment \cite{sitti2021physical}.
In compliant robots, externally imposed mechanical loads can induce structural deformation, giving rise to measurable changes in the internal physical state of the system.
Hydraulic actuation offers a promising physical basis for exploiting this relationship through the coupling between fluid pressure and structural deformation \cite{Polygerinos2017SoftRobotics}.
In hydraulically steerable instruments, mechanical power is transmitted from a proximal driving unit to a compliant distal actuator through fluidic channels.
This actuation principle has been demonstrated in steerable microguidewires, microcatheters, and soft-tip catheters for vascular navigation \cite{Kang2021HydraulicGuidewire,Gopesh2021HydraulicMicrocatheter,Kang2026HydraulicCatheter}.
Conversely, deformation imposed by the surrounding environment can alter the geometry of the hydraulic chamber and induce changes in fluid pressure.
This bidirectional fluid-structure coupling allows the compliant actuator to serve as both a motion-generating element and a mechanical transducer, with the working fluid providing a common medium for mechanical power transmission and the transmission of sensory information.

The feasibility of intrinsic fluidic sensing has been demonstrated in several soft robotic systems.
Lindenroth et al. established pressure- and volume-based methods for intrinsic force estimation and control in miniature fluidic robots for endoluminal interventions \cite{Lindenroth2022IntrinsicForce,Lindenroth2023IntrinsicForceControl}.
Joshi and Paik demonstrated that actuator force and displacement could be estimated from the internal fluidic states of pneumatic actuators \cite{Joshi2023Sensorless}, while Zou et al. developed a fluidic sensing strategy to perceive robot-environment interactions without additional embedded sensing elements \cite{Zou2024RetrofitSensing}.
More recently, Malas et al. demonstrated multiaxial intrinsic force sensing using a multichambered hydraulic actuator \cite{Malas2025MultiaxisForce}.
Extending these sensing principles to slender robotic catheters introduces specific challenges.
During endoluminal navigation, contact may occur at multiple locations along the compliant distal segment, and the resulting deformation depends on the local anatomical constraints.
Furthermore, when steering and sensing share a single hydraulic circuit, pressure changes induced by active actuation can obscure those arising from external contact.
Although these factors complicate the reconstruction of individual contact forces, changes in mechanical constraint can still provide useful information for recognizing impeded advancement and guiding subsequent catheter manipulation.
How to exploit such information while preserving the compact architecture of a hydraulically steerable catheter remains relatively underexplored.

Here, we present a hydraulic robotic catheter with embodied
contact sensing for endoluminal navigation, as illustrated
in Fig.~\ref{fig:concept}.
The catheter integrates active distal steering and contact
sensing within a single hydraulic circuit through a
dual-material bending actuator with an asymmetric stiffness
distribution and a centrally located hydraulic chamber.
By exploiting bidirectional fluid-structure coupling, the actuator enables directional bending through fluid injection and converts contact-induced deformation into measurable hydraulic pressure changes following the release of the steering input.
This design enables mechanical interaction sensing without dedicated distal sensing components.
The steering and sensing capabilities are experimentally characterized under controlled conditions and further evaluated during navigation in a bronchial phantom.
The proposed approach offers a potential route toward miniaturized robotic catheters with embodied sensing capabilities for contact-aware endoluminal interventions.

\section{Methods}
\label{sec:methods}

The proposed robotic catheter incorporates a hydraulic bending actuator that enables both active distal
steering and embodied contact sensing through a single
hydraulic circuit.

\subsection{Fabrication of the Hydraulic Bending Actuator}
\label{sec:actuator_fabrication}
\begin{figure*}[pos=t,width=\textwidth]
    \centering
    \includegraphics[width=\textwidth]{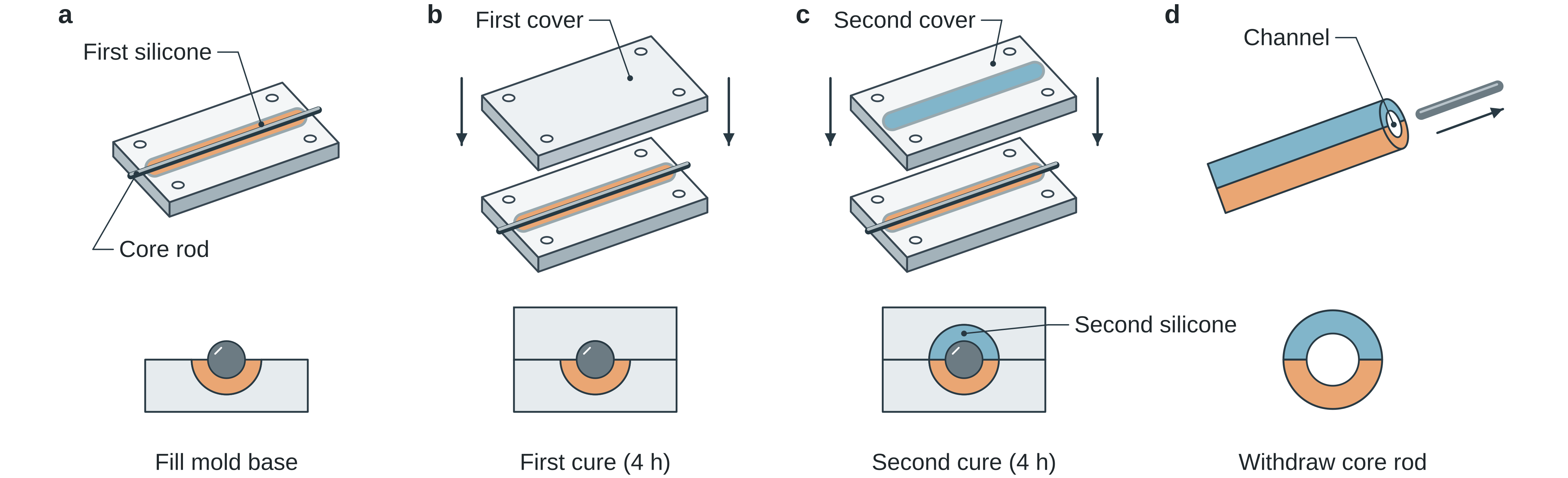}
    \caption{\textbf{Two-stage molding of the hydraulic bending actuator.}
    (a) Injection of the softer silicone around the core rod.
    (b) Curing of the first layer with the first cover in place.
    (c) Assembly of the second cover and curing of the stiffer
    silicone against the first layer. (d) Removal of the core
    rod to form the central channel. The lower row shows the
    corresponding cross-sections.}
    \label{fig:actuator_fabrication}
\end{figure*}

To produce directional bending with a centrally located chamber,
the actuator wall was made stiffer on one side than on the other.
Two silicones of different stiffnesses were molded sequentially
around a removable core rod (Fig.~\ref{fig:actuator_fabrication}).
The rod was kept on the longitudinal axis of the mold throughout
both stages to maintain the alignment of the chamber.

For the prototype presented in this paper, Dragon Skin 10 MEDIUM
and Dragon Skin 30 (Smooth-On, Inc., USA) were selected as the
softer and stiffer materials, respectively.
Before each molding stage, components A and B of the corresponding
silicone were mixed and degassed under vacuum for 10~min.
In the first stage, the softer silicone was injected into the
mold base around the core rod and degassed for a further 30~min
(Fig.~\ref{fig:actuator_fabrication}(a)). The first cover was
then fitted, and the silicone was allowed to cure for 4~h
(Fig.~\ref{fig:actuator_fabrication}(b)).

Then, the first cover was removed, leaving the cured layer and the
core rod in the mold base. The stiffer silicone was injected
into the cavity of the second cover and degassed for 30~min.
The second cover was aligned with the mold base and fitted
in place. The second silicone was allowed to cure against the
first layer for 4~h (Fig.~\ref{fig:actuator_fabrication}(c)).

After demolding, the core rod was withdrawn to expose the
central channel (Fig.~\ref{fig:actuator_fabrication}(d)).
The distal end of the channel was sealed, and the proximal end
was connected to a syringe through hydraulic tubing to form
a closed circuit.

\subsection{Volume-Driven Modeling of the Hydraulic Bending Actuator}
\label{sec:actuator_modeling}

When fluid is injected into the central chamber, the softer
side of the actuator stretches more than the stiffer side,
causing the actuator to bend toward the stiffer
side~\cite{zhang2024pneumatic,zhang2025kinematic}.
To determine how the actuator accommodates a prescribed volume, a quasi-static model was developed that
minimizes the elastic strain energy of the two silicone regions subject to a common volume constraint.

\begin{figure}[pos=tbp]
    \centering
    \includegraphics[width=\columnwidth]{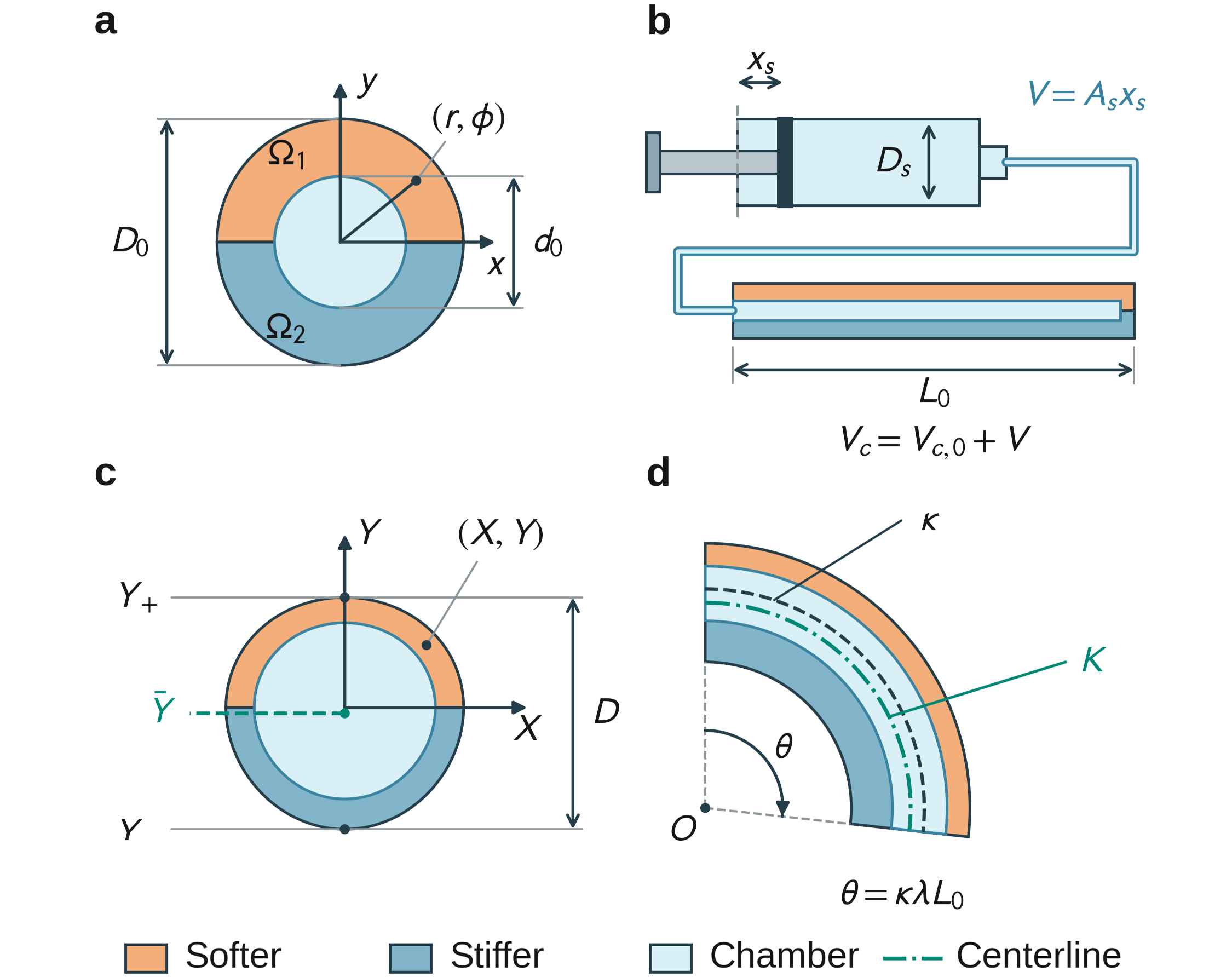}
    \caption{\textbf{Geometry of the volume-driven actuator model.}
    (a) Initial cross-section and material coordinates $(r,\phi)$.
    (b) Nominal volume displaced by the syringe plunger.
    (c) Deformed cross-section with spatial coordinates $(X,Y)$,
    transverse diameter $D$, and midpoint $\bar Y$.
    (d) Bending angle $\theta$, signed reference-line curvature
    $\kappa$, and geometric centerline curvature magnitude $K$.}
    \label{fig:actuator_modeling}
\end{figure}

The initially straight actuator is represented as a tube of
active length $L_0$, outer diameter $D_0$, and concentric
chamber diameter $d_0$. The softer and stiffer silicones occupy the half-annuli $\Omega_1$ and $\Omega_2$, respectively
(Fig.~\ref{fig:actuator_modeling}(a)). 
During bending, longitudinal lines are approximated by concentric circular arcs. The
cross-section can change shape but is assumed uniform along
the active length. The model allows axial stretch and neglects gravity, inertia, and local end effects.

\subsubsection{Constitutive Model}

To account for the difference in stiffness between the two
half-annuli, each silicone is modeled as an incompressible
neo-Hookean solid with its own shear
modulus~\cite{marechal2021toward}. The strain energy density
per unit reference volume in region $i$ is
\begin{equation}
 W_i=\frac{\mu_i}{2}(I_1-3),\qquad
 I_1=\operatorname{tr}(\mathbf{F}^{\mathsf T}\mathbf{F}),
 \label{eq:strain_energy_density}
\end{equation}
where $\mu_i$ is the shear modulus and $\mathbf{F}$ is the
deformation gradient. Under uniaxial stretch $s$ with traction-free
lateral surfaces, the nominal tensile stress is
$S_i(s)=\mu_i(s-s^{-2})$. Given the nominal stress $M_i$ at a
reference stretch $s_{\mathrm{ref}}$, the effective shear modulus
is estimated as
\begin{equation}
 \mu_i=\frac{M_i}{s_{\mathrm{ref}}-s_{\mathrm{ref}}^{-2}}.
 \label{eq:shear_modulus}
\end{equation}

\subsubsection{Volume-Constrained Kinematics}

Evaluating the strain energy requires a description of the
deformations compatible with the volume delivered by the
syringe. For a plunger displacement $x_s$ measured from the
initial fluid-filled state, the nominal injected volume shown
in Fig.~\ref{fig:actuator_modeling}(b) is
\begin{equation}
 V=A_s x_s=\frac{\pi D_s^2}{4}x_s,
 \label{eq:syringe_volume}
\end{equation}
where $D_s$ and $A_s$ denote the syringe bore diameter and
piston area, respectively. For an incompressible fluid in a
leak-free circuit, the displaced volume is distributed between
the distal chamber and the hydraulic transmission system.
The volume balance is
\begin{equation}
 V=(V_c-V_{c,0})+V_s,\qquad V_{c,0}=\frac{\pi d_0^2}{4}L_0,
 \label{eq:volume_compatibility}
\end{equation}
where $V_c$ and $V_{c,0}$ are the current and initial chamber
volumes, respectively, and $V_s$ is the additional volume
accommodated by deformation of the syringe, tubing, and
connections. For the unconstrained bending model, $V_s$ is
neglected, giving $V_c=V_{c,0}+V$. The contribution of
transmission compliance to pressure changes at fixed plunger
position is considered in Section~\ref{sec:contact_sensing}.

To satisfy the prescribed chamber volume while allowing the
wall to stretch and bend, the deformation is represented by
two successive mathematical mappings. Let $(r,\phi)$ denote
the initial polar coordinates of a point in the wall, with
$d_0/2\leq r\leq D_0/2$ and $\sin\phi>0$ in $\Omega_1$.
An intermediate radial deformation increases the
chamber area by $V/L_0$ while preserving the cross-sectional
area of the silicone wall,
\begin{equation}
 f(r)=\sqrt{r^2+\frac{V}{\pi L_0}},\qquad b=f(D_0/2).
 \label{eq:radial_mapping}
\end{equation}
Here, $b$ is the intermediate outer radius. The second step
introduces bending, axial stretch, and a change in cross-sectional
shape while preserving the prescribed chamber volume. The
deformed coordinates $(X,Y)$ in Fig.~\ref{fig:actuator_modeling}(c)
are described by the trial mapping
\begin{equation}
 \begin{aligned}
 X&=\frac{f(r)\cos\phi}{\alpha\sqrt{\lambda}},\\
 Y+\frac{\kappa Y^2}{2}
   &=\frac{\alpha f(r)\sin\phi}{\sqrt{\lambda}} .
 \end{aligned}
 \label{eq:deformation_mapping}
\end{equation}
The reference line through the cross-sectional origin has axial
stretch $\lambda>0$ and signed curvature $\kappa$. Positive
curvature denotes bending toward the stiffer side. The parameter
$\alpha>0$ allows unequal stretches along the two transverse
axes. A longitudinal line at coordinate $Y$ has axial stretch
$\lambda_z=\lambda(1+\kappa Y)$.

Since $f(r)f'(r)=r$, the cross-sectional area ratio $J_A$ and
local volume ratio $J$ satisfy
\begin{equation}
 J_A=\frac{1}{\lambda(1+\kappa Y)},\qquad
 J=J_A\lambda_z=1 .
 \label{eq:incompressibility}
\end{equation}
The map therefore preserves the volume of each silicone region.
The transformation from the intermediate to the bent configuration
also preserves the volume enclosed by the chamber boundary.
Consequently, $V_c=\pi f(d_0/2)^2 L_0$, as required by
Eq.~\eqref{eq:volume_compatibility} with $V_s=0$.

\subsubsection{Energy Minimization and Configuration Prediction}

The volume constraint fixes the intermediate radius $f(r)$
but leaves the transverse deformation parameter $\alpha$,
axial stretch $\lambda$, and curvature $\kappa$ undetermined.
Their equilibrium values minimize the total strain energy.
To evaluate the strain invariant $I_1$ in
Eq.~\eqref{eq:strain_energy_density}, we introduce the
dimensionless variables
\begin{equation}
 q=\frac{2\kappa\alpha b}{\sqrt{\lambda}},\quad
 z=\frac{f(r)\sin\phi}{b},\quad
 \tau=\frac{r^2}{f(r)^2}.
 \label{eq:dimensionless_variables}
\end{equation}
Positive axial stretch is ensured by restricting $|q|<1$ and taking
$1+\kappa Y=\sqrt{1+qz}$. Differentiating the trial map and
including the local axial stretch gives
\begin{equation}
 \begin{aligned}
 G_x&=\tau\cos^2\phi+\tau^{-1}\sin^2\phi,\\
 G_y&=\tau\sin^2\phi+\tau^{-1}\cos^2\phi,\\
 I_1&=\frac{G_x}{\lambda\alpha^2}
     +\frac{\alpha^2G_y}{\lambda(1+qz)}
     +\lambda^2(1+qz).
 \end{aligned}
 \label{eq:first_invariant}
\end{equation}

To combine the energy contributions of the two silicones, we
define a stiffness-weighted integral for any scalar field $g$
\begin{equation}
 \langle g\rangle=\sum_{i=1}^2\frac{\mu_i}{2}
 \int_{\Omega_i}g\,r\,\mathrm{d}r\,\mathrm{d}\phi .
 \label{eq:weighted_integral}
\end{equation}
With $A(q)=\langle G_y/(1+qz)\rangle$,
$B(q)=\langle 1+qz\rangle$, and $C=\langle G_x\rangle$,
the total strain energy $U=L_0\langle I_1-3\rangle$ becomes
\begin{equation}
 \frac{U}{L_0}=\frac{C/\alpha^2+\alpha^2 A(q)}{\lambda}
             +\lambda^2B(q)-3\langle 1\rangle .
 \label{eq:reduced_energy}
\end{equation}
For fixed $q$, minimizing with respect to $\alpha$ and $\lambda$
gives
\begin{equation}
 \alpha=\left(\frac{C}{A}\right)^{1/4},\qquad
 \lambda=\left(\frac{\sqrt{CA}}{B}\right)^{1/3}.
 \label{eq:optimal_stretches}
\end{equation}
Substitution reduces the energy per unit initial length to
$3[C A(q)B(q)]^{1/3}-3\langle 1\rangle$. Since $C$ is positive
and independent of $q$, the remaining problem is to minimize
$A(q)B(q)$. The integrals are evaluated by Gauss-Legendre quadrature
over each half-annulus. An interior minimizer satisfies
\begin{equation}
 A'(q)B(q)+A(q)B'(q)=0,
 \label{eq:equilibrium_condition}
\end{equation}
where primes denote differentiation with respect to $q$.
A bracketed root solver (\texttt{fzero} in MATLAB) was used
to solve this scalar equation on the admissible interval.
The corresponding $\alpha$ and $\lambda$ follow from
Eq.~\eqref{eq:optimal_stretches}.

The reference line has deformed length $\lambda L_0$. Its
curvature and the common bending angle of the concentric arcs
(Fig.~\ref{fig:actuator_modeling}(d)) are
\begin{equation}
 \kappa=\frac{q\sqrt{\lambda}}{2\alpha b},\qquad
 \theta=\kappa\lambda L_0 .
 \label{eq:volume_bending_angle}
\end{equation}

To compare the predicted configuration with images of the
actuator, we define the geometric centerline midway between
the two visible outer boundaries in the bending plane.
Evaluating Eq.~\eqref{eq:deformation_mapping} at $r=D_0/2$
and $\sin\phi=\pm1$ gives the boundary coordinates and their
midpoint,
\begin{equation}
 Y_\pm=\frac{\pm2\alpha b}{\sqrt{\lambda}(1+\sqrt{1\pm q})},
 \qquad \bar Y=\frac{Y_++Y_-}{2}.
 \label{eq:outer_boundaries}
\end{equation}
This centerline has length $\lambda L_0(1+\kappa\bar Y)$ and
need not coincide with the reference line. With $D=Y_+-Y_-$,
the predicted centerline curvature magnitude and relative
increase in outer diameter in the bending plane are
\begin{equation}
 K=\left|\frac{\kappa}{1+\kappa\bar Y}\right|,\qquad
 \varepsilon_D=\frac{D-D_0}{D_0}.
 \label{eq:curvature_expansion}
\end{equation}

\subsection{Embodied Contact Sensing}
\label{sec:contact_sensing}

\subsubsection{Sensing Principle}

The bending model describes how the actuator deforms when
fluid is injected in the absence of external contact. During
catheter advancement, contact with the lumen wall can deform
the actuator even when no fluid is injected. To monitor the
resulting pressure changes, the syringe plunger is returned
to its initial position after steering and held fixed during
advancement. From Eq.~\eqref{eq:syringe_volume}, this condition
is expressed as
\begin{equation}
 V=0,\qquad \frac{\mathrm{d}V}{\mathrm{d}t}=0 .
 \label{eq:constant_volume_condition}
\end{equation}
Here $V=0$ denotes zero net volume displaced by the plunger.
The lumen wall may still deform the actuator, and the pressure need not return to its unloaded value.

\begin{figure}
    \centering
    \includegraphics[width=\columnwidth]{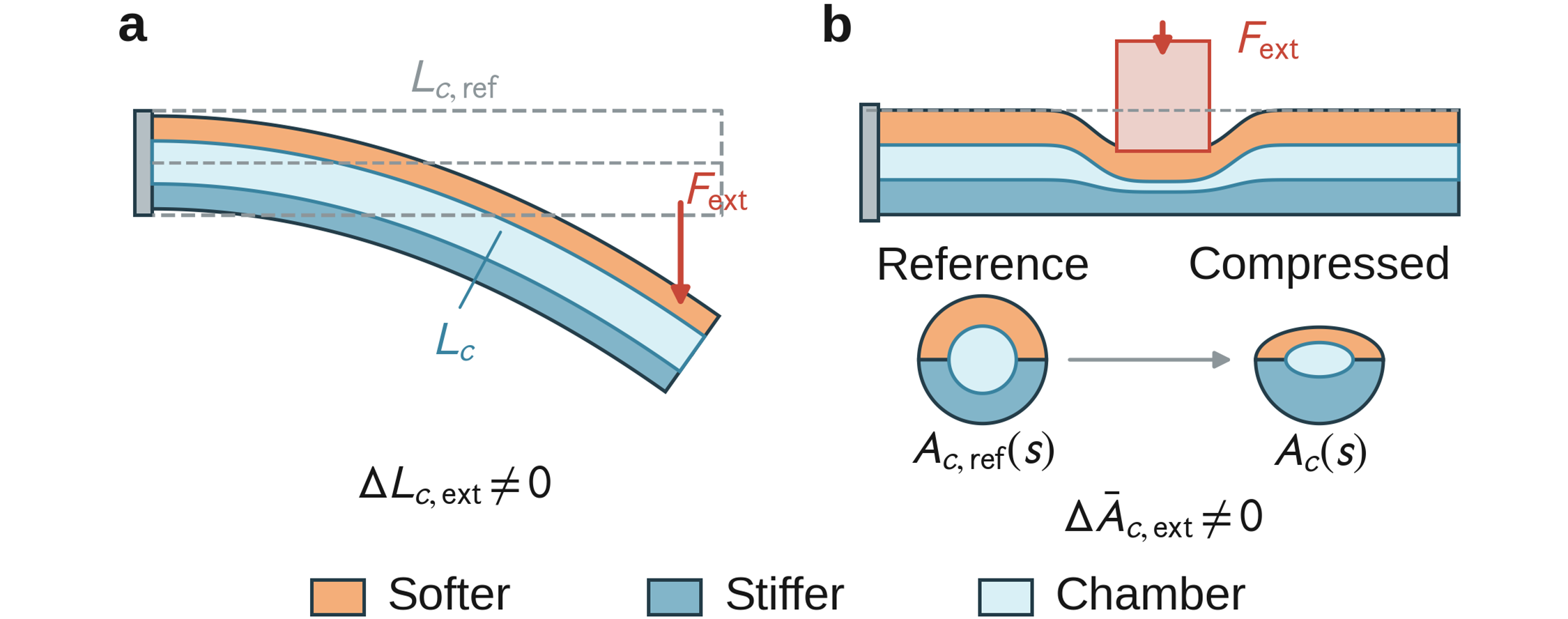}
    \caption{\textbf{Mechanical basis of embodied contact sensing.}
    (a) Bending-induced variation in hydraulic chamber length.
    (b) Compression-induced reduction in hydraulic chamber
    cross-sectional area.
    Dashed outlines indicate the reference configuration.}
    \label{fig:contact_sensing}
\end{figure}

The bending model assumes a uniform cross-section along the
actuator. Under wall contact, however, the chamber geometry
can vary along its length. Bending can alter the chamber
length $L_c$, while local compression can reduce the
cross-sectional area over part of that length
(Fig.~\ref{fig:contact_sensing}). Defining $\bar A_c$ as the
mean cross-sectional area along the chamber accounts for
both effects in the expression for chamber volume,
\begin{equation}
 V_c=\bar A_c L_c .
 \label{eq:sensing_chamber_volume}
\end{equation}

Both external loading and the resulting change in pressure
can alter $L_c$ and $\bar A_c$. To isolate the contribution
of external loading, let $\Delta V_{\mathrm{ext}}$ denote
the volume change that a small change in loading would produce
if the pressure were held at its reference value
$P_{\mathrm{ref}}$. To first order,
\begin{equation}
 \begin{aligned}
 \Delta V_{\mathrm{ext}}\approx{}&
 \bar A_{c,\mathrm{ref}}\Delta L_{c,\mathrm{ext}}
 +L_{c,\mathrm{ref}}\Delta\bar A_{c,\mathrm{ext}} .
 \end{aligned}
 \label{eq:external_volume_variation}
\end{equation}
Both increments on the right are evaluated at the reference
pressure. In the closed circuit, however, pressure also changes,
so the actual chamber volume change $\Delta V_c$ can differ
from $\Delta V_{\mathrm{ext}}$.

With the plunger fixed, Eq.~\eqref{eq:volume_compatibility}
requires $\Delta V_c+\Delta V_s=0$. For small quasi-static
perturbations, pressure gradients along the circuit and direct
external compression of the transmission line are neglected.
Linearization about the reference state gives
\begin{equation}
 \begin{aligned}
 \Delta V_c &\approx \Delta V_{\mathrm{ext}}+C_c\Delta P,\\
 \Delta V_s &\approx C_s\Delta P ,
 \end{aligned}
 \label{eq:sensing_volume_balance}
\end{equation}
where $\Delta P=P-P_{\mathrm{ref}}$. The local chamber and
transmission compliances are
\begin{equation}
 C_c=\left.\frac{\partial V_c}{\partial P}\right|_{\boldsymbol{\xi},\mathrm{ref}},
 \qquad
 C_s=\left.\frac{\mathrm{d}V_s}{\mathrm{d}P}\right|_{\mathrm{ref}} .
 \label{eq:effective_compliance}
\end{equation}
The external loading and constraint conditions
$\boldsymbol{\xi}$ are held fixed when evaluating $C_c$.
The transmission compliance is retained because it contributes
to the pressure response at fixed plunger position. Substituting
Eq.~\eqref{eq:sensing_volume_balance} into the volume balance
yields
\begin{equation}
 \Delta P\approx-\frac{\Delta V_{\mathrm{ext}}}{C_{\mathrm{eff}}},
 \qquad C_{\mathrm{eff}}=C_c+C_s .
 \label{eq:contact_pressure_response}
\end{equation}
For positive effective compliance, deformation that tends to
reduce chamber volume raises the pressure, whereas deformation
that tends to increase chamber volume lowers it. Changes in
length and area may reinforce or offset each other.

\subsubsection{Pressure-Based Contact Monitoring}

Because contact can either raise or lower the circuit pressure,
the pressure signal is evaluated relative to the state immediately
preceding advancement. Once the plunger has returned to its
initial position and the pressure has stabilized, the reference
pressure is calculated from $N_{\mathrm{ref}}$ consecutive
samples recorded by a proximal pressure transducer,
\begin{equation}
 P_{\mathrm{ref}}=
 \frac{1}{N_{\mathrm{ref}}}\sum_{k=1}^{N_{\mathrm{ref}}}P_k ,
 \label{eq:reference_pressure}
\end{equation}
where $P_k$ denotes the $k$th sample in the reference interval.
During advancement, the signed pressure change is calculated as
\begin{equation}
 \Delta P(t)=P(t)-P_{\mathrm{ref}} ,
 \label{eq:pressure_change}
\end{equation}
where $P(t)$ is the instantaneous circuit pressure.

The magnitude and sign of $\Delta P(t)$ are interpreted as indicators of changes in mechanical constraint
relative to the reference state. 
The signal represents the combined response of the chamber to external deformation and does not uniquely determine the force at an individual contact site.

\begin{figure*}
    \centering
    \includegraphics[width=\textwidth]{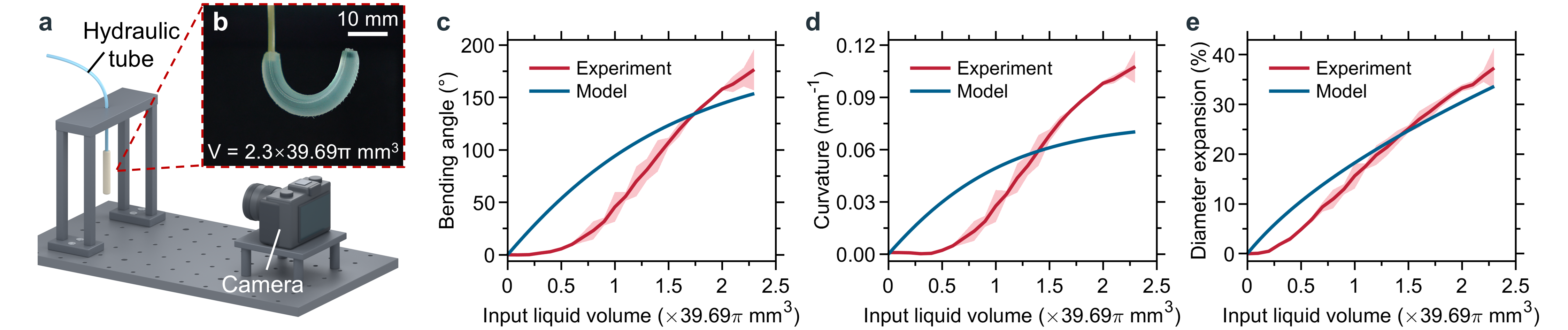}
    \caption{\textbf{Bending characterization and evaluation
    of the volume-driven model.}
    (a) Setup for image-based measurements of actuator deformation.
    (b) Representative actuator configuration at the maximum
    input volume of $2.3\times39.69\pi$~mm$^3$.
    (c-e) Measured and predicted bending angle (c), centerline
    curvature (d), and relative outer diameter expansion (e)
    as functions of nominal input volume. Each horizontal axis
    is scaled by $39.69\pi$~mm$^3$, the volume displaced by
    1~mm of plunger travel. Red curves show the means of five measurements, and the shaded bands extend five standard deviations for visibility.}
    \label{fig:bending_characterization}
\end{figure*}
\section{Results}
\label{sec:results}

\subsection{Bending Characterization and Model Evaluation}
\label{sec:bending_validation}

The fabricated hydraulic bending actuator had an
initial outer diameter of $D_0=3.00$~mm, a central chamber
diameter of $d_0=1.60$~mm, and an active length of $L_0=30.0$~mm.

Model predictions were obtained from the prototype dimensions
and material properties without fitting any parameters to the
measured deformation. The manufacturer reported nominal
tensile stresses at 100\% elongation of 22~psi (0.152~MPa)
for Dragon Skin 10 MEDIUM and 86~psi (0.593~MPa) for
Dragon Skin 30~\cite{smoothonDS10medium,smoothonDS30}.
At a reference stretch of $s_{\mathrm{ref}}=2$,
Eq.~\eqref{eq:shear_modulus} yielded effective shear moduli
of $\mu_1=0.0867$~MPa and $\mu_2=0.339$~MPa, respectively.
The model was implemented in MATLAB using Gauss-Legendre
quadrature with 32 radial and 64 angular nodes for each
semiannular material region.

For bending characterization, the actuator was suspended
vertically from a rigid support so that it could bend without
contacting surrounding surfaces
(Fig.~\ref{fig:bending_characterization}(a)).
The hydraulic circuit was filled with pure water.
A linear actuator (LA30021D, INSPIRE-ROBOTS, China)
with a rated positioning accuracy of 0.06 mm
drove the plunger of a syringe with an internal diameter of
$D_s=12.6$~mm and a piston area of $A_s=39.69\pi$~mm$^2$.
The plunger displacement was increased from 0 to 2.3~mm in
0.1~mm increments, giving 24 nominal input volumes from
0 to $2.3\times39.69\pi$~mm$^3$.

The actuator exhibited nonlinear bending accompanied by
radial expansion with increasing input volume
(Supplementary Movie S1).
The mean bending angle increased from approximately
$6^\circ$ at $0.5\times39.69\pi$~mm$^3$ to
$176.6^\circ$ at $2.3\times39.69\pi$~mm$^3$,
at which the actuator assumed a nearly semicircular
configuration (Fig.~\ref{fig:bending_characterization}(b,c)).
At the maximum input volume, the mean centerline curvature
reached $0.108~\mathrm{mm}^{-1}$, and the mean outer
diameter increased by 37.3\% relative to its initial
value (Fig.~\ref{fig:bending_characterization}(d,e)).

The model predicted an increase in all three quantities with
input volume but generally overestimated deformation at low
volumes and underestimated it at high volumes
(Fig.~\ref{fig:bending_characterization}(c-e)).
At the maximum input volume, the predicted bending angle,
centerline curvature, and relative increase in outer diameter
were $153.7^\circ$, $0.070~\mathrm{mm}^{-1}$, and 33.6\%,
respectively. Across the 24 input volumes, the root-mean-square
errors between the predictions and the experimental means were
$33.4^\circ$ for bending angle, $0.023~\mathrm{mm}^{-1}$
for centerline curvature, and $3.3\%$ for
relative outer diameter expansion.

\subsection{Embodied Contact Sensing under Path Constraints}
\label{sec:contact_characterization}

\begin{figure*}
    \centering
    \includegraphics[width=\textwidth]{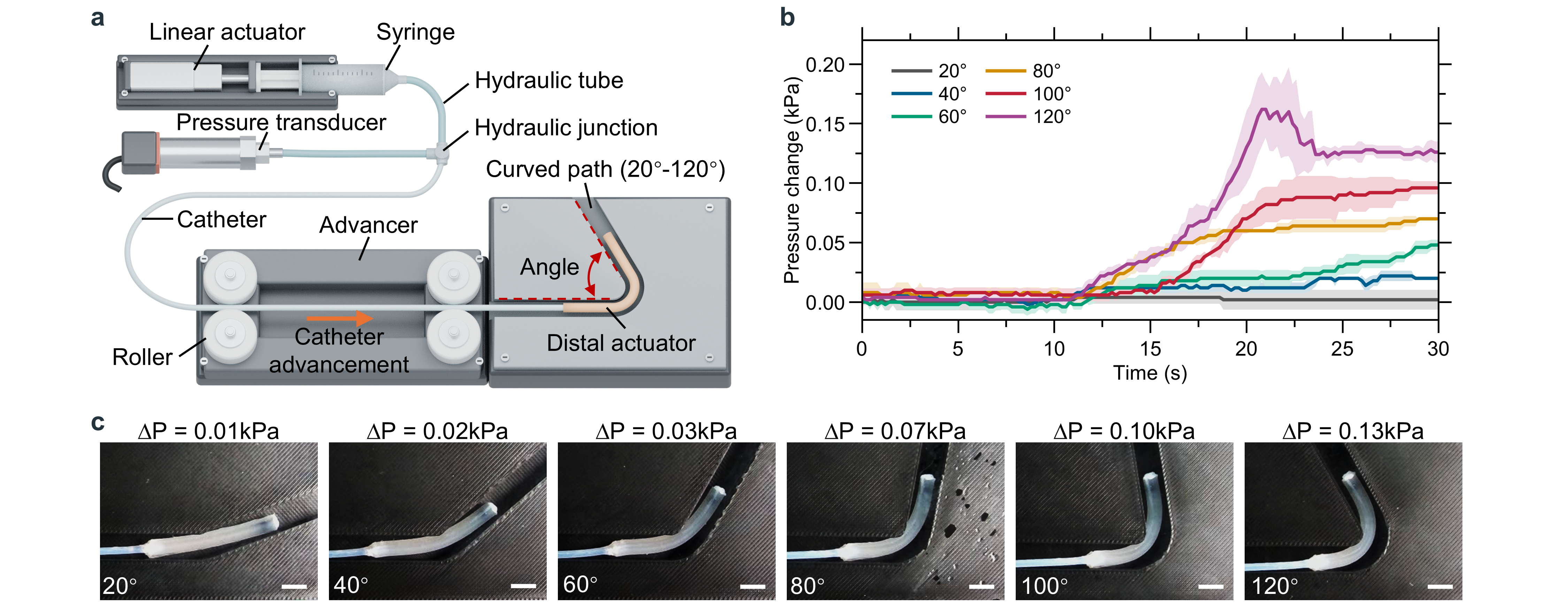}
    \caption{\textbf{Hydraulic pressure response during catheter
    advancement through curved channels.}
    (a) Experimental setup. The catheter was advanced by rollers
    while the syringe plunger remained fixed at its initial position.
    (b) Pressure change relative to the reference pressure for
    six prescribed bend angles. Solid curves show the mean of
    five trials, and shaded bands indicate standard deviation.
    (c) Representative images of the distal actuator in each
    channel. The annotations above the images give the pressure
    changes associated with the illustrated configurations.
    Scale bars, 5~mm.}
    \label{fig:contact_characterization}
\end{figure*}

To examine the hydraulic pressure response to external
constraints, the syringe plunger was held fixed
at its initial position while the catheter was advanced
through six curved channels
(Fig.~\ref{fig:contact_characterization}(a)).
The channels were fabricated from polylactic acid with bend angles ranging from $20^\circ$ to $120^\circ$
in $20^\circ$ increments. All channels had a uniform
width of 5.6~mm and a centerline bend radius of 3.0~mm.
A roller-based advancer moved the catheter at
about 1.5~mm/s.
A proximal pressure transducer (QDW90A, Xuyang Qidian, China)
with a measurement range of 0-10~kPa and a rated
accuracy of 0.1\% FS recorded the circuit pressure.
The signal was sampled at 10~Hz.
The reference pressure was averaged over 2~s
before advancement, and the pressure change $\Delta P$ was
calculated using Eq.~\eqref{eq:pressure_change}.

During the first 10~s of the 30~s observation interval, the
mean pressure change relative to the reference pressure,
$\Delta P$, remained within $0.01$~kPa for all six paths
(Fig.~\ref{fig:contact_characterization}(b)). The pressure
traces then diverged as the catheter advanced through the bends.
The mean pressure change increased monotonically
with the prescribed bend angle. It remained close to zero
for the $20^\circ$ path and reached approximately 0.13~kPa
for the $120^\circ$ path. The distal actuator conformed to the curved sections
of the channels, with progressively greater bending
at larger path angles
(Fig.~\ref{fig:contact_characterization}(c)
and Supplementary Movies S2).
Thus, with the plunger held fixed, the pressure response
varied with the degree of bending imposed by the channel.

\subsection{Contact-Aware Navigation in a Bronchial Phantom}
\label{sec:bronchial_navigation}
\begin{figure*}
    \centering
    \includegraphics[width=\textwidth]{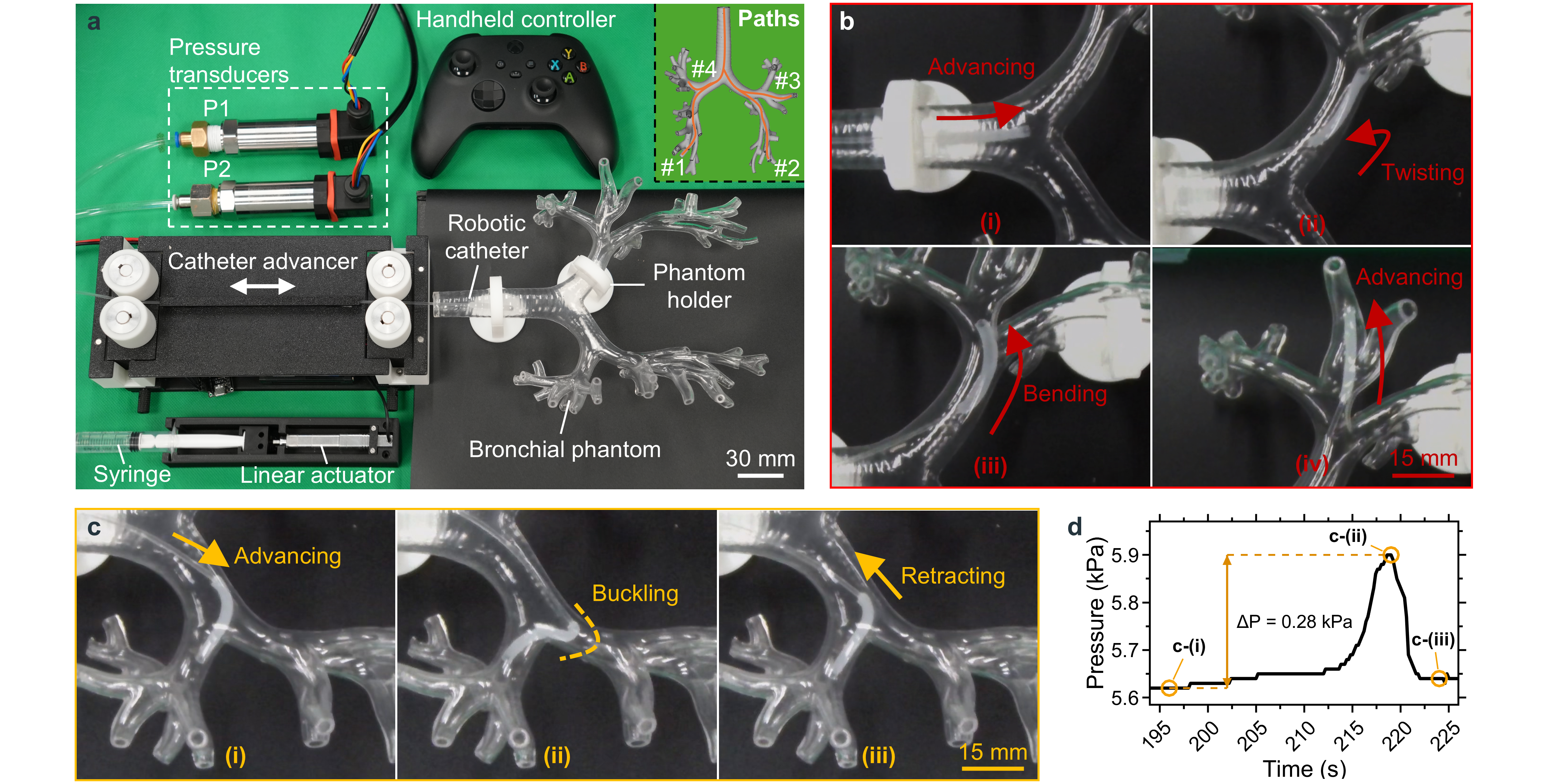}
    \caption{\textbf{Steering and contact sensing in a bronchial
    phantom.}
    (a) Experimental setup. The inset shows
    the four predefined paths.
    (b) Navigation along Path~\#3, showing (i) advancement,
    (ii) axial rotation, (iii) hydraulic bending, and
    (iv) entry into the target branch.
    (c) Representative sequence along Path~\#4, showing
    (i) advancement, (ii) local buckling at a bifurcation,
    and (iii) retraction.
   (d) Hydraulic pressure recorded by P1 during the navigation sequence in (c). Orange circles mark the pressure readings corresponding to frames (i)-(iii), and the double-headed arrow indicates a pressure increase of 0.28~kPa from (i) to (ii).}
    \label{fig:bronchial_navigation}
\end{figure*}

Active steering and contact sensing were then evaluated
together in a transparent bronchial phantom
(Fig.~\ref{fig:bronchial_navigation}(a)).
Four navigation tasks were performed along predefined
paths targeting different bronchial branches, as illustrated
in the inset of Fig.~\ref{fig:bronchial_navigation}(a)
and demonstrated in Supplementary Movies S3.
The phantom was made of resin (Taobao).
The setup included a handheld controller, a roller-based
catheter advancer, and a syringe driven by a linear actuator.
The operator monitored catheter motion using an external camera.

Steering pressures could exceed 10~kPa, whereas the pressure
changes associated with externally imposed bending were much
smaller. To accommodate both ranges, two proximal pressure
transducers were connected in parallel to the same hydraulic
circuit. P1 (QDW90A, Xuyang
Qidian, China, 0-10~kPa)
recorded pressure during contact sensing, and
P2 (QDW90A, Xuyang
Qidian, China, 0-200~kPa)
monitored steering pressure. The rated accuracies of P1
and P2 were 0.1\% FS.
The rated overload pressure of P1 exceeded the maximum steering
pressure, allowing both transducers to remain connected
throughout navigation.

In a representative trial along Path~\#3
(Fig.~\ref{fig:bronchial_navigation}(b)), the catheter was
advanced to a bifurcation and rotated about its longitudinal
axis to orient the bending plane toward the target branch.
Hydraulic actuation then bent the distal segment toward the
branch opening. Once aligned, the catheter was advanced into
the target branch.

The sequence along Path~\#4 illustrates the pressure response
to an obstruction during advancement
(Fig.~\ref{fig:bronchial_navigation}(c,d)). After the steering
input was released, the syringe plunger was held fixed at its
initial position. At 196~s, P1 recorded a hydraulic pressure
of 5.62~kPa as the catheter advanced. The distal actuator
encountered resistance at a bifurcation and buckled locally
with continued advancement. At 219~s, when buckling was visible,
the pressure was 5.90~kPa, an increase of 0.28~kPa relative
to the reading at 196~s.
The catheter was then retracted
to relieve the constraint. By 224~s, the buckling had subsided
and the pressure had fallen to 5.64~kPa, 0.02~kPa above
the reading at 196~s.

\section{Discussion}
\label{sec:discussion}

The proposed catheter integrates active steering and
embodied contact sensing within a single hydraulic circuit.
The compliant actuator itself serves as a sensing element,
eliminating the need for dedicated distal sensors and
additional signal transmission pathways. This design
offers a compact solution for contact-aware robotic
navigation in confined anatomical environments.
However, the performance of both steering and sensing
depends on the mechanical behavior of the compliant
actuator, which presents challenges for deformation
modeling and pressure signal interpretation.

The volume-driven model captured the overall deformation
trends but exhibited discrepancies at low and high input
volumes (Fig.~\ref{fig:bending_characterization}).
The overestimation of bending at low input volumes may partly
result from neglecting the volumetric compliance of the
syringe and connecting tubing. At larger deformations, the
simplified neo-Hookean material model and the assumptions
of constant curvature and a uniform cross-section may limit
prediction accuracy. Incorporating independently measured
hydraulic compliance and more comprehensive hyperelastic
material characterization could improve the model.
Furthermore, radial expansion during actuation reduces
the available clearance in narrow lumens. Circumferential
reinforcement could help limit this expansion, although
its influence on bending and contact sensing would need
to be evaluated.

The current sensing approach is also subject to several
limitations. As shown in Figs.~\ref{fig:contact_characterization}
and~\ref{fig:bronchial_navigation}, both path-induced bending
and local buckling produced increases in hydraulic pressure.
Under distributed contact, a single pressure measurement
cannot uniquely determine the location or magnitude of
individual contact forces. Combining pressure measurements
with catheter motion or imaging information could help
distinguish normal advancement from unintended obstruction.
Moreover, contact sensing is currently restricted to periods
after the steering input is released. Modeling the
pressure response associated with fluid injection could
potentially enable contact monitoring during active steering.

Finally, the navigation experiments were limited to a bronchial phantom under controlled conditions.
The effects of tissue compliance, surface lubrication, and respiratory motion on steering and contact sensing remain to be investigated. Future studies in compliant phantoms, followed by ex vivo and in vivo validation, could further assess the robustness of the proposed approach under physiological conditions.
Comparative studies with and without pressure feedback would also help quantify its contribution to navigation performance and the reduction of excessive catheter-tissue loading.

\section{Conclusion}
\label{sec:conclusion}

This paper presented a hydraulic robotic catheter that
integrates active steering and embodied contact sensing
within a single hydraulic circuit without requiring
dedicated distal sensors. A volume-driven mechanical
model was developed to characterize the bending behavior
of the dual-material actuator, which achieved a maximum
mean bending angle of $176.6^\circ$. Experiments in
curved channels and a bronchial phantom demonstrated
the feasibility of monitoring contact-induced deformation
through hydraulic pressure changes during catheter
advancement following active steering. 
Future work
will focus on actuator miniaturization, improved modeling
accuracy, and simultaneous steering and contact sensing.
Further validation under physiological conditions will
assess the potential of this approach to improve the
safety of robotic endoluminal navigation.

\section*{Declaration of Competing Interest}

T. Zhang, Z. Li, Z. Jia, and W. Yuan are named inventors on a Chinese patent application (No. 202611749945.2) filed by The Chinese University of Hong Kong related to the technology described in this work. The remaining authors declare no competing interests.

\section*{Declaration of generative AI use}

The authors used ChatGPT (GPT-6.3 Astra, OpenAI) for
language editing and assistance with schematic
illustrations. All AI-assisted content was reviewed
and edited by the authors, who take full responsibility
for the final manuscript.

\printcredits

\balance
\bibliographystyle{elsarticle-num-fixed}
\bibliography{cas-refs}

\end{document}